\RequirePackage{fix-cm}
\documentclass[11pt,a4paper]{article}
\usepackage[width=156mm,top=26mm,bottom=24mm,headheight=22pt,headsep=8mm,footskip=12mm]{geometry}
\usepackage{fontspec}
\usepackage{amsmath,amssymb,booktabs,tabularx,array,graphicx,xcolor,fancyhdr}
\usepackage{caption,tikz,colortbl}
\usepackage[unicode,colorlinks=true,bookmarksnumbered=true]{hyperref}
\definecolor{ink}{HTML}{141C25}
\definecolor{slate}{HTML}{435363}
\definecolor{accent}{HTML}{125B61}
\definecolor{hair}{HTML}{AABBC1}
\definecolor{shade}{HTML}{EFF4F5}
\hypersetup{linkcolor=accent,citecolor=accent,urlcolor=accent,
  pdftitle={Applications and Extensions of Heuristic Learning: Joint Optimization and Incremental Module Replacement in Robotics and Computer Vision},
  pdfauthor={Jiachen Zeng and Xiaoxiao Long},
  pdfsubject={Joint optimization and incremental module replacement in robotics and computer vision}}
\newcommand{\projectlink}{\href{https://github.com/giogio444/heuristic-learning}{github.com/giogio444/heuristic-learning}}
\fancypagestyle{titlepage}{\fancyhf{}
  \fancyfoot[L]{\footnotesize\color{slate}\textsuperscript{*}Corresponding author.}
  \fancyfoot[R]{\sffamily\footnotesize\color{slate}Technical report\quad\textperiodcentered\quad 30 December 2026}
  \renewcommand{\headrule}{\relax}}
\newcommand{\parttitle}{Method}
\renewcommand{\headrule}{\hbox to\headwidth{\color{hair}\leaders\hrule height .4pt\hfill}}
\makeatletter
\renewcommand\section{\@startsection{section}{1}{0pt}{-11pt plus -2pt minus -1pt}{4.4pt}{\bfseries\fontsize{16.6}{19.5}\selectfont\color{ink}}}
\renewcommand\subsection{\@startsection{subsection}{2}{0pt}{-6.5pt plus -2pt minus -1pt}{1.5pt}{\bfseries\fontsize{12.6}{15}\selectfont\color{ink}}}
\renewcommand\@seccntformat[1]{\textcolor{accent}{\csname the#1\endcsname}\hspace{.64em}}
\makeatother
\newcommand{\best}[1]{\textbf{#1}}
\newcommand{\lead}[1]{\textbf{#1}\enspace}
\newcommand{\higher}{\ensuremath{\uparrow}}
\newcommand{\loweris}{\ensuremath{\downarrow}}
\newcolumntype{L}{>{\raggedright\arraybackslash}X}
\newcommand{\thd}[1]{{\small\bfseries #1}}
\newcommand{\thtwo}[2]{\raisebox{-.5pt}{\shortstack[r]{\rule{0pt}{10.3pt}\thd{#1}\\[1.5pt]\thd{#2}}}}
\newcommand{\groupbreak}{\arrayrulecolor{hair}\midrule[.35pt]\arrayrulecolor{slate}}
\newenvironment{results}[2]{%
  \par\addvspace{7pt}\noindent\begin{minipage}{\linewidth}
  \captionof{table}{#2}\label{tab:#1}
  \fontsize{10.1}{12.4}\selectfont
  \setlength{\tabcolsep}{4.5pt}\setlength{\extrarowheight}{1.2pt}
  \renewcommand{\arraystretch}{1.21}
  \setlength{\aboverulesep}{0pt}\setlength{\belowrulesep}{0pt}
  \arrayrulecolor{slate}\ignorespaces
}{\end{minipage}\par\addvspace{6pt}}
\newcommand{\tnote}[1]{\par\vspace{3.2pt}{\raggedright\fontsize{9.3}{11.5}\selectfont\color{slate}#1\par}}
\newcommand{\tabref}[1]{Table~\ref{tab:#1}}
\newcommand{\figref}{Figure~\ref{fig:g1}}
\newcommand{\appref}[1]{Appendix~\ref{app:#1}}
\newcommand{\newpart}[1]{\clearpage\renewcommand{\parttitle}{#1}}
\begin{document}
\color{ink}

\thispagestyle{titlepage}
\begingroup\centering
{\fontsize{20.35}{24}\selectfont\bfseries Applications and Extensions of Heuristic Learning\par}
{\fontsize{13.4}{16.5}\selectfont
Joint Optimization and Incremental Module Replacement\\
in Robotics and Computer Vision\par}
\vspace{5pt}
{\fontsize{12.6}{15.2}\selectfont Jiachen Zeng\qquad Xiaoxiao Long\textsuperscript{*}\par}
\vspace{-3pt}
{\fontsize{11.4}{13.5}\selectfont Nanjing University\par}
\vspace{-1pt}
{\sffamily\small\textcolor{slate}{Project page}\enspace\projectlink\par}
\endgroup
\vspace{6pt}
{\centering\large\bfseries Abstract\par}
\vspace{1pt}
\begingroup
\leftskip=12pt\rightskip=12pt
\fontsize{10.6}{13.1}\selectfont
A solver may need a different solution for every input even when the rules for finding one stay the same. In Heuristic Learning, proposed by Jiayi Weng, a coding agent studies execution traces and encodes what it learns from feedback in the solver itself. We study this approach in motion retargeting, robot arm planning, multi-object tracking, and camera motion estimation. We introduce two extensions. \textbf{Joint optimization across modules} evaluates combinations of programs by task outcome without passing gradients between modules. \textbf{Incremental module replacement} compares implementations on identical inputs to identify which decisions a simple rule can take over and which capabilities it must preserve. We include both extensions in a reusable \hyperref[app:skill]{agent Skill} that pairs recurring failures with experiments to diagnose them.

We also test rapid adaptation and generalization across robots. A large language model (LLM) adapted the retargeter to a new robot in one revision. On held-out layouts, the planner’s mean solve time was lower after five LLM revisions than after one.

On 17 indoor videos, we re-evaluated a 758-line geometric camera motion solver on two CPU cores against WildPose, a 1.045-billion-parameter network on an A10 GPU and four CPU cores. The solver achieved \textbf{34.25\% lower mean absolute trajectory error} at \textbf{6.42$\times$ the inference speed} of WildPose.\par
\endgroup

\section{Introduction}
A collision checker can tell a planner where a robot's elbow would hit a shelf. The planner can then find a detour. If the elbow catches on the shelf edge across many searches, those same records can help us change the search rule so the planner anticipates similar collisions in unfamiliar layouts.

In Heuristic Learning (HL), Weng~\cite{weng,beyond} gives a coding agent the task of revising the solver. The agent reads execution traces and task feedback, identifies a possible cause of failure, and turns that explanation into a testable change to the program. The change might preserve a single intermediate value or replace the entire solution algorithm.

We study this process in four tasks in robotics and computer vision. Each human motion calls for a new sequence of joint angles, and each video has its own camera trajectory. The geometric constraints between joints and the relationships between projections of a point across views can remain stable.

Whether a rule works often depends on several modules. In our early experiments, making a robot's reference poses more faithful to a human demonstration made them harder for the controller to track. This observation motivated \textbf{joint optimization across modules}. We can evaluate any combination of geometric solvers, discrete search procedures, and neural networks by its final task performance. Our second extension, \textbf{incremental module replacement}, holds the available information fixed. We give one decision at a time to a simple rule and study new errors to identify the capabilities we still need.

\lead{Rapid adaptation and generalization.} An LLM can retain the geometric and search rules and use feedback from a new robot to adapt the program in a few revisions. We count revisions, freeze the program, and test it on inputs withheld during adaptation.

\newpart{Learning from execution}
\section{How heuristic learning accumulates experience}
\subsection{From an execution error to a program change}

Weng calls the decision program, test cases, history, and update mechanism a heuristic system~\cite{weng}. On input $x$, program $P_t$ produces an output $y$ and records a trace $\tau$ of its decisions. Between runs, the coding agent\footnote{We used OpenAI Codex to develop and test the solvers, analyze results, and help draft, translate, and edit this report.} uses the trace and task feedback $m(x,y)$ to infer what went wrong. It revises the program and runs both versions on the same inputs.

Errors can arise in one decision or build up over several. The agent traces the first deviation back to its source and predicts which intermediate results a revision should change.

\subsection{Testing a revision with paired runs}

Following Weng's revised ImageNet exploration procedure~\cite{skill}, we compare both versions on the same inputs. We check that decisions change where the diagnosis predicts. If the original error persists despite a higher score, the diagnosis still needs testing.

\subsection{What makes a task amenable to heuristic learning?}

Can a common set of rules generate many different solutions? Can an agent discover these rules from limited feedback? The first question concerns the structure of solutions. The second concerns the difficulty of learning. A problem may have a short solution program that is very hard to infer from failures.

\lead{Stable relationships can generate diverse solutions.} Every joint position along a robot arm's path depends on the shelf layout. The rules for extending paths, checking collisions, and connecting paths can stay the same. Computing the details at run time lets the solver generate outputs far more complex than its rules.

Consider a sharp turn near the end of a path. It constrains how fast the arm can move along an earlier straight segment. Propagating speed limits backward from the goal tells the solver where to start braking on this particular path. One rule coordinates decisions across time and applies to paths of different lengths and curvatures.

\lead{The observations can resolve the ambiguity that matters.} Overlapping video clips record some of the same camera motion, so each clip provides a check on the other estimate. In tracking, two explanations may fit every observation. If swapping two athletes' identities after a complete occlusion explains the same boxes and velocities, those observations alone cannot recover their identities.

\lead{A failure can explain a class of errors.} A fast verifier offers little guidance if it returns the same score for every infeasible path. A trace may instead show that a collision-free path exceeds a torque limit under load at a sharp bend. The agent can then test how the shape of the bend interacts with the speed profile. The explanation also makes predictions for other paths with sharp bends.

\lead{Local improvements can accumulate.} A tracker can extrapolate velocity while athletes remain visible. During a missed detection, it can retain nearby tracks as evidence for identifying an athlete who reappears. This change preserves how the tracker handles uninterrupted motion. A rule that covers a recurring situation adds a capability. Adding an exception for every new example eventually amounts to memorizing the examples.

These hypotheses, drawn from four studies, link adaptation to generalization. Robot dimensions and joint conventions can change while the geometry persists. Isolating the robot-specific details may let the agent revise those alone. Tests on new motions and scenes then establish how far the rules transfer.

\newpart{Two extensions}
\section{Two extensions for systems with multiple modules}
An upstream program $A$ produces $z=A(x)$, and a downstream program $B$ returns $y=B(z)$. Varying how $A$ produces $z$ reveals how the modules interact. Fixing $z$ and changing $B$ reveals which computations we can remove.

\subsection{Joint optimization across modules}

In retargeting, $A$ maps a demonstration to a reference trajectory and $B$ tracks it. Prior work shows that artifacts in the reference can impair tracking~\cite{gmr}. We fix SONIC's weights~\cite{sonic} and compare the executed motion with the reference to assess tracking and with the demonstration to assess imitation.

In \figref, the reference calls for nearly $30^\circ$ of waist pitch, but the waist barely rotates. The coding agent assigns part of the forward lean to the pelvis and replays the motion in simulation.

\par\addvspace{6pt}
\begin{minipage}{\linewidth}
\centering
\resizebox{\linewidth}{!}{
\begingroup
\begin{tikzpicture}[x=.5pt,y=-.5pt,line cap=round,line join=round,inner sep=0pt,outer sep=0pt]
\path[use as bounding box] (0,0) rectangle (1000,366);
\definecolor{fink}{HTML}{1D2A3E}
\definecolor{fsky}{HTML}{E5F1FF}
\definecolor{fBefore}{HTML}{DA6950}
\definecolor{fwhite}{HTML}{FFFFFF}
\definecolor{fslate}{HTML}{435369}
\definecolor{fnavy}{HTML}{204E7A}
\definecolor{fsteel}{HTML}{A7C6E3}
\definecolor{fhair}{HTML}{DCE4ED}
\definecolor{fAccent}{HTML}{7345BF}
\definecolor{fAccentText}{HTML}{573294}
\definecolor{fAccentHead}{HTML}{EFE6FF}
\definecolor{fPanelBg}{HTML}{FAF8FF}
\definecolor{fAccentStroke}{HTML}{BCA4E5}
\definecolor{fItemStroke}{HTML}{D9CCF0}
\definecolor{fpine}{HTML}{066963}
\definecolor{fAfter}{HTML}{058B83}
\definecolor{fsea}{HTML}{DFF5F0}
\definecolor{faqua}{HTML}{91CEC4}
\definecolor{fFeedbackText}{HTML}{AD482F}
\definecolor{fFeedbackEdge}{HTML}{E7AD9C}
\definecolor{fflow}{HTML}{D36144}
\definecolor{farrow}{HTML}{35648F}
\path[draw=fsteel,fill=fsky,rounded corners=3pt,line width=0.5pt] (5,6) rectangle (222,42);
\path[draw=fsteel,fill=fwhite,rounded corners=4pt,line width=0.5pt] (5,49) rectangle (222,306);
\node[anchor=center,text=fnavy,font={\bfseries\fontsize{8.9}{9.9}\selectfont}] at (113.5,24) {Reference and execution};
\path[draw=fAccentStroke,fill=fAccentHead,rounded corners=3pt,line width=0.5pt] (246,6) rectangle (475,42);
\path[draw=fAccentStroke,fill=fPanelBg,rounded corners=4pt,line width=0.5pt] (246,49) rectangle (475,306);
\draw[fAccent,line width=0.81pt] (293.640,19.545) -- (289.590,24) -- (293.640,28.455);
\draw[fAccent,line width=0.81pt] (303.360,19.545) -- (307.410,24) -- (303.360,28.455);
\draw[fAccent,line width=0.81pt] (300.444,17.52) -- (296.556,30.48);
\node[anchor=center,text=fAccentText,font={\bfseries\fontsize{9.3}{10.3}\selectfont}] at (374.5,24) {Coding agent};
\path[draw=faqua,fill=fsea,rounded corners=3pt,line width=0.5pt] (499,6) rectangle (734,42);
\path[draw=faqua,fill=fwhite,rounded corners=4pt,line width=0.5pt] (499,49) rectangle (734,306);
\node[anchor=center,text=fpine,font={\bfseries\fontsize{9.3}{10.3}\selectfont}] at (616.5,24) {SONIC replay};
\path[draw=fsteel,fill=fsky,rounded corners=3pt,line width=0.5pt] (758,6) rectangle (995,42);
\path[draw=fsteel,fill=fwhite,rounded corners=4pt,line width=0.5pt] (758,49) rectangle (995,306);
\node[anchor=center,text=fnavy,font={\bfseries\fontsize{9.3}{10.3}\selectfont}] at (876.5,24) {Mean error (mm)};

\draw[farrow,line width=0.9pt] (224.5,176) -- (238,176);
\fill[farrow] (244,176) -- (234.6,171.7) -- (236.5,176) -- (234.6,180.3) -- cycle;
\draw[fAccent,line width=0.9pt] (477.5,176) -- (491,176);
\fill[fAccent] (497,176) -- (487.6,171.7) -- (489.5,176) -- (487.6,180.3) -- cycle;
\draw[fAfter,line width=0.9pt] (736.5,176) -- (750,176);
\fill[fAfter] (756,176) -- (746.6,171.7) -- (748.5,176) -- (746.6,180.3) -- cycle;
\path[draw=fhair,fill=fwhite,rounded corners=3pt,line width=0.5pt] (13,58) rectangle (110,264);
\node[anchor=north west,inner sep=0pt] at (27.751,63) {\includegraphics[width=35.249pt]{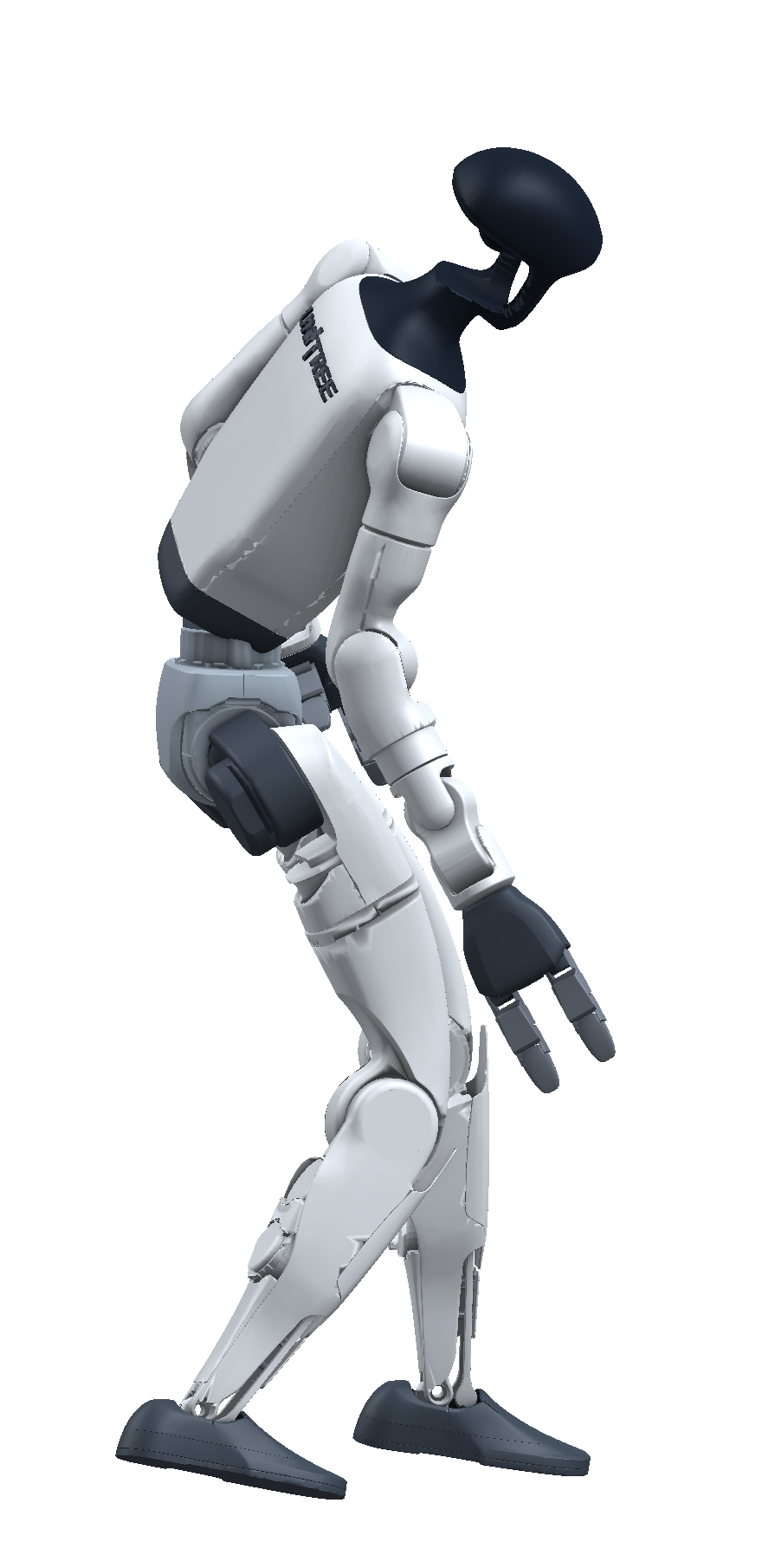}};
\node[anchor=center,text=fnavy,font={\sffamily\fontsize{8.4}{9.4}\selectfont}] at (61.5,219.5) {Reference};
\node[anchor=center,text=fink,font={\sffamily\fontsize{8.9}{9.9}\selectfont}] at (61.5,241.5) {29.8°};
\path[draw=fhair,fill=fwhite,rounded corners=3pt,line width=0.5pt] (117,58) rectangle (214,264);
\node[anchor=north west,inner sep=0pt] at (131.751,63) {\includegraphics[width=35.249pt]{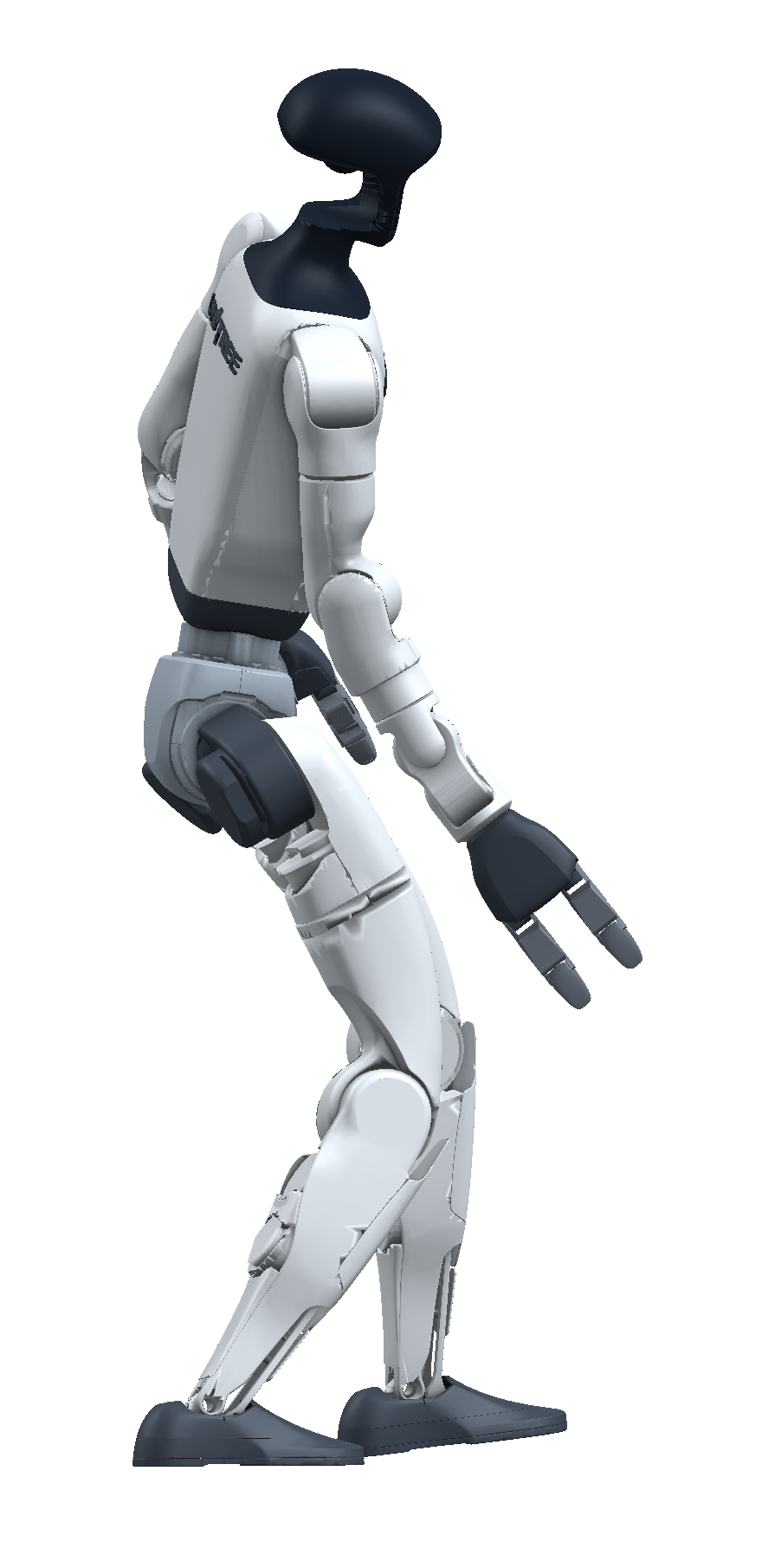}};
\node[anchor=center,text=fnavy,font={\sffamily\fontsize{8.4}{9.4}\selectfont}] at (165.5,219.5) {Executed};
\node[anchor=center,text=fink,font={\sffamily\fontsize{8.9}{9.9}\selectfont}] at (165.5,241.5) {−0.2°};
\node[anchor=center,text=fslate,font={\sffamily\fontsize{8.2}{9.2}\selectfont}] at (113.5,284) {Waist pitch};
\path[draw=fItemStroke,fill=fwhite,rounded corners=3pt,line width=0.475pt] (256,59) rectangle (465,132);
\fill[fAccentHead,rounded corners=2.5pt] (266,70) rectangle (293,94);
\node[anchor=center,text=fAccentText,font={\sffamily\bfseries\fontsize{7.4}{8.4}\selectfont}] at (279.5,82) {01};
\node[anchor=west,text=fink,font={\sffamily\bfseries\fontsize{8.5}{9.5}\selectfont}] at (303,82) {Find the mismatch};
\node[anchor=west,text=fslate,font={\sffamily\fontsize{8.4}{9.4}\selectfont}] at (267,109) {The waist barely rotates.};
\path[draw=fItemStroke,fill=fwhite,rounded corners=3pt,line width=0.475pt] (256,141) rectangle (465,214);
\fill[fAccentHead,rounded corners=2.5pt] (266,152) rectangle (293,176);
\node[anchor=center,text=fAccentText,font={\sffamily\bfseries\fontsize{7.4}{8.4}\selectfont}] at (279.5,164) {02};
\node[anchor=west,text=fink,font={\sffamily\bfseries\fontsize{8.5}{9.5}\selectfont}] at (303,164) {Revise the rule};
\node[anchor=west,text=fslate,font={\sffamily\fontsize{8.1}{9.1}\selectfont}] at (267,191) {Pelvis takes 75\% of the lean.};
\path[draw=fItemStroke,fill=fwhite,rounded corners=3pt,line width=0.475pt] (256,223) rectangle (465,296);
\fill[fAccentHead,rounded corners=2.5pt] (266,234) rectangle (293,258);
\node[anchor=center,text=fAccentText,font={\sffamily\bfseries\fontsize{7.4}{8.4}\selectfont}] at (279.5,246) {03};
\node[anchor=west,text=fink,font={\sffamily\bfseries\fontsize{8.5}{9.5}\selectfont}] at (303,246) {Recompute pitch};
\node[anchor=center,text=fslate,font={\sffamily\fontsize{9}{10}\selectfont}] at (294,273) {29.8°};
\draw[fAccent,line width=0.8pt] (334,273) -- (375.6,273);
\fill[fAccent] (381,273) -- (372.54,269.13) -- (374.25,273) -- (372.54,276.87) -- cycle;
\node[anchor=center,text=fAccentText,font={\sffamily\fontsize{9}{10}\selectfont}] at (419,273) {17.6°};
\path[draw=fhair,fill=fwhite,rounded corners=3pt,line width=0.5pt] (509.5,58) rectangle (614.5,264);
\node[anchor=north west,inner sep=0pt] at (513.072,69) {\includegraphics[width=49.428pt]{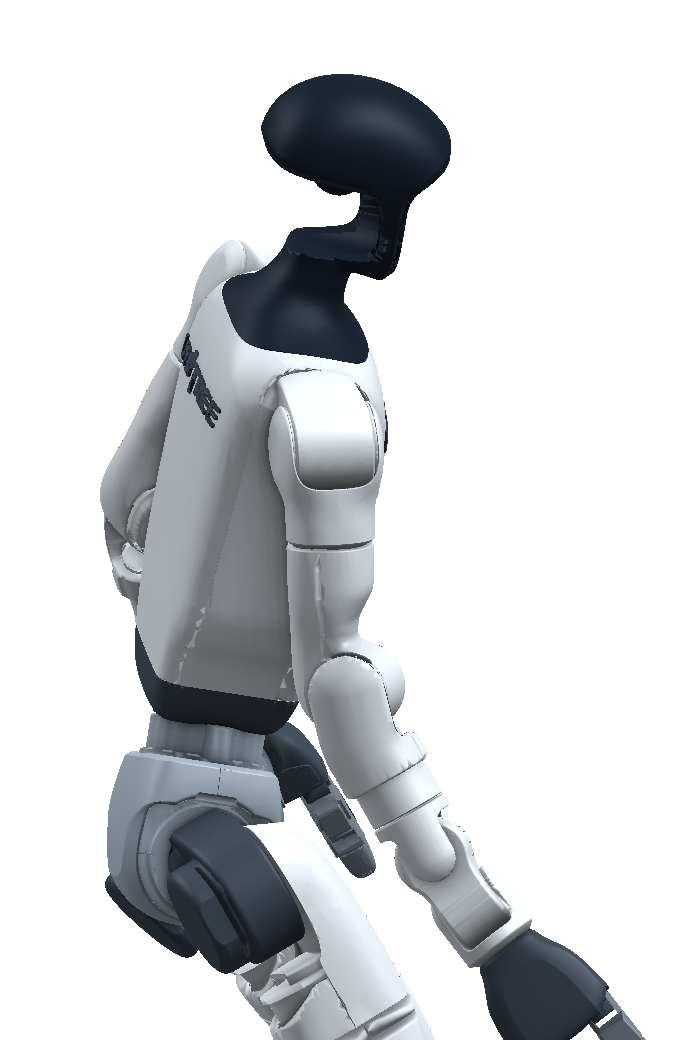}};
\node[anchor=center,text=fFeedbackText,font={\sffamily\bfseries\fontsize{8.6}{9.6}\selectfont}] at (562,241.5) {Before};
\path[draw=fhair,fill=fwhite,rounded corners=3pt,line width=0.5pt] (618.5,58) rectangle (723.5,264);
\node[anchor=north west,inner sep=0pt] at (622.072,69) {\includegraphics[width=49.428pt]{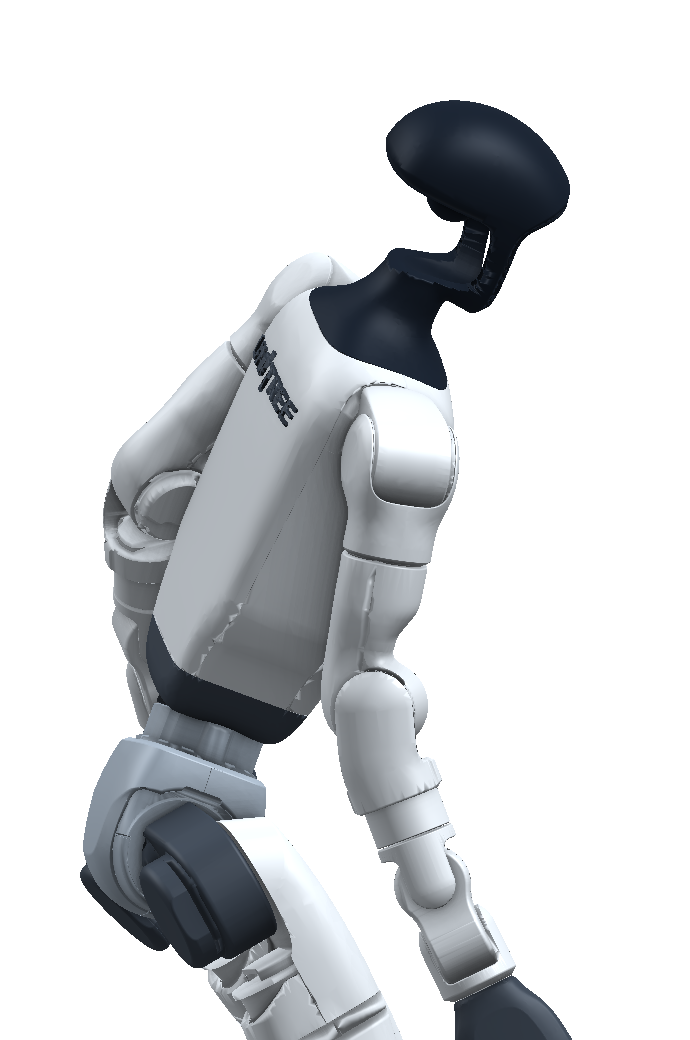}};
\node[anchor=center,text=fpine,font={\sffamily\bfseries\fontsize{8.6}{9.6}\selectfont}] at (671,241.5) {After};
\node[anchor=center,text=fslate,font={\sffamily\fontsize{8.2}{9.2}\selectfont}] at (616.5,284) {Same controller weights};
\fill[fBefore,rounded corners=1.3pt] (788,73) rectangle (804,80.5);
\node[anchor=west,text=fFeedbackText,font={\sffamily\fontsize{7.8}{8.8}\selectfont}] at (811,77) {Before};
\fill[fAfter,rounded corners=1.3pt] (888,73) rectangle (904,80.5);
\node[anchor=west,text=fpine,font={\sffamily\fontsize{7.8}{8.8}\selectfont}] at (911,77) {After};
\node[anchor=west,text=fink,font={\sffamily\fontsize{8.6}{9.6}\selectfont}] at (775,109.5) {Retargeting};
\fill[fBefore,rounded corners=1.3pt] (775,124) rectangle (902.139,131.5);
\node[anchor=east,text=fink,font={\sffamily\fontsize{7.8}{8.8}\selectfont}] at (977,128) {85.90};
\fill[fAfter,rounded corners=1.3pt] (775,142) rectangle (905.156,149.5);
\node[anchor=east,text=fpine,font={\sffamily\fontsize{7.8}{8.8}\selectfont}] at (977,146) {87.94};
\node[anchor=west,text=fink,font={\sffamily\fontsize{8.6}{9.6}\selectfont}] at (775,176.5) {Tracking};
\fill[fBefore,rounded corners=1.3pt] (775,191) rectangle (824.257,198.5);
\node[anchor=east,text=fink,font={\sffamily\fontsize{7.8}{8.8}\selectfont}] at (977,195) {33.28};
\fill[fAfter,rounded corners=1.3pt] (775,209) rectangle (814.9,216.5);
\node[anchor=east,text=fpine,font={\sffamily\fontsize{7.8}{8.8}\selectfont}] at (977,213) {26.96};
\node[anchor=west,text=fink,font={\sffamily\fontsize{8.6}{9.6}\selectfont}] at (775,243.5) {Imitation};
\fill[fBefore,rounded corners=1.3pt] (775,258) rectangle (917.992,265.5);
\node[anchor=east,text=fink,font={\sffamily\fontsize{7.8}{8.8}\selectfont}] at (977,262) {96.62};
\fill[fAfter,rounded corners=1.3pt] (775,276) rectangle (915.844,283.5);
\node[anchor=east,text=fpine,font={\sffamily\fontsize{7.8}{8.8}\selectfont}] at (977,280) {95.17};
\draw[fflow,rounded corners=5pt,line width=.875pt,dash pattern=on 3pt off 2.5pt] (875,307) -- (875,342) -- (361,342) -- (361,314);
\fill[fflow] (361,307) -- (356.356,317.152) -- (361,315.1) -- (365.644,317.152) -- cycle;
\path[draw=fFeedbackEdge,fill=fwhite,rounded corners=7pt,line width=0.48pt] (529,327) rectangle (707,357);
\node[anchor=center,text=fFeedbackText,font={\sffamily\fontsize{8.3}{9.3}\selectfont}] at (618,342) {Revise after replay};
\end{tikzpicture}%
\endgroup%
}%

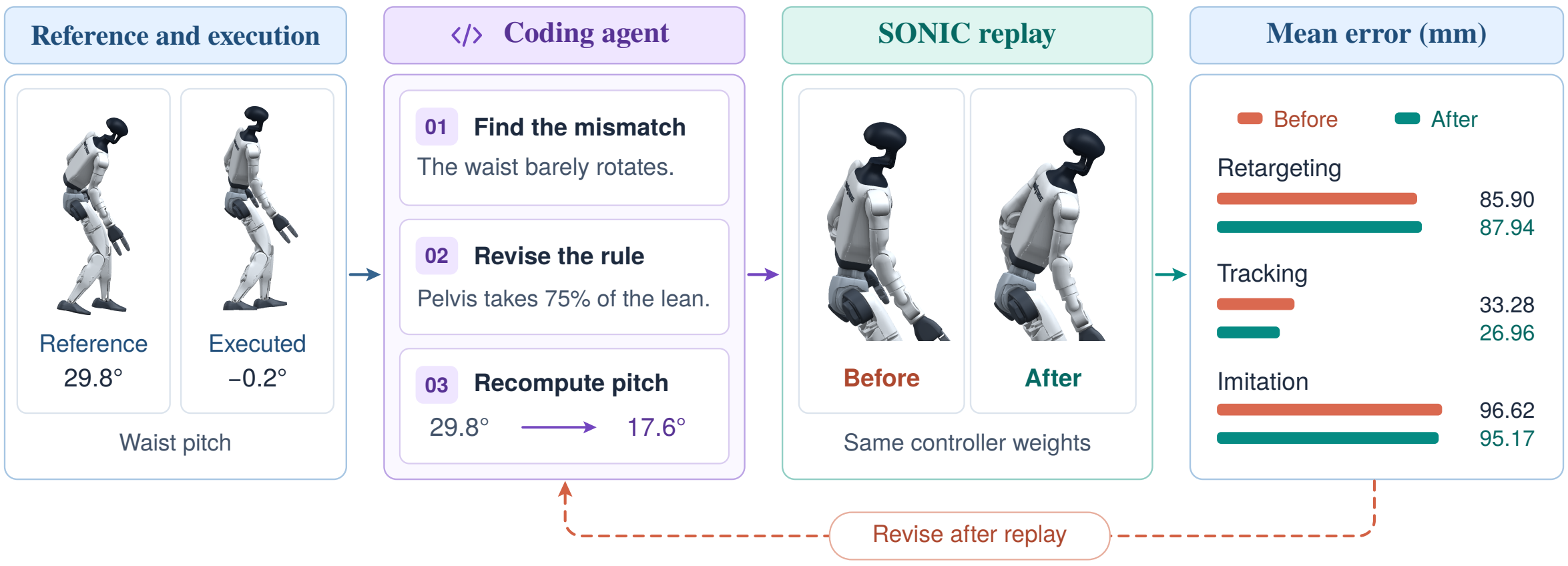
\captionof{figure}{\textbf{Tracking feedback changes the retargeting rule.} Only the allocation of forward lean changes. The controller stays fixed. Bars show mean errors over the full clip.}\label{fig:g1}
\end{minipage}\par\addvspace{5pt}

Retargeting error rose by 2.04~mm, yet tracking error fell by 6.32~mm and imitation improved. Retargeting error alone would have ruled out this change.

When both modules can change, we cross their original and revised versions. We evaluate each pair by task outcome without passing gradients between modules. Consider path search and timing. A shorter path may take longer to execute if it has sharp turns.

Write $S_{ij}$ for the score of $(A_i,B_j)$, with 0 for the original and 1 for the revision. When higher scores are better, the gain over the best single change is
\[
  G = S_{11}-\max\{S_{10},\,S_{01}\}.
\]

\subsection{Replacing complex modules one decision at a time}

We fix the upstream output, give one decision to a simple rule, and inspect disagreements. After occlusion, a tracker could match people to their last positions or extrapolate from earlier velocities first. Both rules see the same observations but retain different motion information.

If identities switch repeatedly at crossings, we test whether relative positions of nearby tracks resolve the ambiguity. Where motion alone is inconclusive, we test the value of appearance features.

We assess overall scores, individual capabilities, and cost separately. Similar tracking scores can mask large differences in how well a tracker follows one player. Faster association may barely affect total latency if detection dominates.

\newpart{Robotics and computer vision}
\section{Applying heuristic learning across tasks}

\subsection{Four solvers and the rules they learned}

In robotics, the value of a reference pose or a geometric path depends on how well the robot can execute it. In vision, observations from nearby frames often reveal whether a match was reliable. \tabref{overview} summarizes the rules we revised in each solver. \appref{solvers} gives the algorithms in detail.

\begin{results}{overview}{\textbf{How feedback changed the solver in each task.}}
\setlength{\tabcolsep}{4pt}
\renewcommand{\arraystretch}{1.12}
\begin{tabularx}{\linewidth}{p{.155\linewidth}p{.230\linewidth}p{.227\linewidth}L}
\toprule
\rowcolor{shade}
\thd{Task} & \thd{Failure mode} & \thd{Core algorithm} & \thd{Revised rule} \\
\midrule
\raggedright Motion retargeting & \raggedright More accurate poses can be harder to track. & \raggedright Damped least squares and contact correction & Share the lean with the pelvis. Choose its share by replaying the motion. \\
\groupbreak
\raggedright Robot arm planning & \raggedright Shorter paths can require more braking. & \raggedright Bidirectional search and path timing & Plan each arm separately, synchronize, and propagate speed limits backward under load. \\
\groupbreak
\raggedright Multi-object tracking & \raggedright Identities can switch when targets cross. & \raggedright Motion extrapolation and linear assignment & Retain nearby tracks through gaps. Use relative motion to check identities on return. \\
\groupbreak
\raggedright Camera motion estimation & \raggedright A moving foreground can be mistaken for a static background. & \raggedright RootSIFT, bundle adjustment, and sparse optical flow & Check relative rotations in the overlap. Relocalize from a neighboring map if they drift. \\
\bottomrule
\end{tabularx}
\end{results}

\subsection{Comparisons and evaluation scope}

\lead{Inputs and splits.} Methods in each comparison receive the same types of inputs. For tracking, we distinguish access to appearance features and to future frames. We freeze each program before evaluating generalization.

\lead{Implementation and timing.} We re-evaluated our compact, single-file programs on the original splits. For external baselines we did not rerun, we use the recorded results. We time retargeting separately from the full pipeline, time only association in tracking, and report startup costs separately for camera motion estimation.

Code counts exclude shared dependencies. Line counts also exclude comments, docstrings, and blank lines. Bold entries mark the better values within a comparison. We compute changes before rounding. \appref{intervals} reports confidence intervals for the main differences.

\section{Results of joint optimization}

\subsection{How tracking feedback changes retargeting}

\textbf{Pivot Lite} estimates trunk lean from the hips and shoulders, assigns a share to the pelvis, and solves for waist and limb poses by damped least-squares inverse kinematics~\cite{dls}. If limbs interpenetrate, it separates them along the contact normal and smooths only the resulting correction.

The trade-off illustrated in \figref{} recurred in \textbf{15 of 30} development clips. Reference poses moved farther from the human demonstration, yet both tracking and imitation errors fell (\appref{ablation}).

We compare Pivot Lite with EMR v0.2.10~\cite{emr,emrcode} in MuJoCo~\cite{mujoco} on G1. Both use the same SOMA motions~\cite{soma} and SONIC weights~\cite{weights}. Retargeting error compares the reference with the demonstration, tracking error compares execution with the reference, and imitation error compares execution with the demonstration. We held out 52 new clips and re-evaluated 945 valid clips from the original set.

\newpart{Joint optimization}
\begin{results}{g1}{\textbf{Motion retargeting and tracking on G1 with SONIC.} Errors are in millimeters.}
\begin{tabularx}{\linewidth}{lLrrrrr}
\toprule
\rowcolor{shade}
\thd{Split} & \thd{Method} & \thd{Completed \higher} & \thd{Retargeting \loweris} & \thd{Tracking \loweris} & \thd{Imitation \loweris} & \thd{Penetration \loweris} \\
\midrule
New & EMR & \best{51/52} & 69.12 & 38.62 & 89.42 & 0.288\% \\
 & Pivot Lite & \best{51/52} & \best{65.21} & \best{34.80} & \best{79.99} & \best{0.000\%} \\
\groupbreak
Original & EMR & \best{935/945} & 70.22 & 40.74 & 92.69 & \best{0.045\%} \\
 & Pivot Lite & 933/945 & \best{64.19} & \best{35.77} & \best{80.48} & 0.169\% \\
\bottomrule
\end{tabularx}
\tnote{All clips count equally, including failures. Penetration is the share of frames with self-penetration over 10~mm.}
\end{results}

Both methods completed 51 of the 52 new clips. Pivot Lite reduced tracking error by \textbf{9.9\%} and imitation error by \textbf{10.6\%} relative to EMR. On the original set, all three mean errors were lower, but Pivot Lite completed two fewer clips and had a higher self-penetration rate.

\subsection{Retargeting cost and end-to-end runtime}

We use controller replay to select rules. The final program produces references directly. End-to-end timing covers conversion, retargeting, and simulation replay.

\begin{results}{cost}{\textbf{Retargeting code size and runtime.} Changes are relative to EMR.}
\begin{tabularx}{\linewidth}{Lrrr}
\toprule
\rowcolor{shade}
\thd{Metric} & \thd{EMR} & \thd{Pivot Lite} & \thd{Change} \\
\midrule
Lines of code \loweris & 3,627 & \best{105} & $-$97.1\% \\
Source size (bytes) \loweris & 236,061 & \best{3,679} & $-$98.4\% \\
\groupbreak
Retargeting (ms/frame) \loweris & 1.844 & \best{0.613} & $3.01\times$ speedup \\
Full pipeline (ms/frame) \loweris & 8.350 & \best{7.267} & $-$13.0\% \\
\bottomrule
\end{tabularx}
\tnote{Mean CPU time after warm-up on the same machine, over 8,460 frames from 47 clips in 100STYLE~\cite{style}.}
\end{results}

The \textbf{105-line} retargeter ran \textbf{3.01$\times$} as fast as EMR, reducing end-to-end time by \textbf{13.0\%}.

\subsection{Jointly optimizing path search and speed}

A short path with sharp turns can require more time to traverse. We synchronize paths found by separate bidirectional trees, propagate speed limits back from the goal, and select speeds in a forward pass.

On one CPU core, we paired each search algorithm (VAMP~\cite{vamp} or ours) with each timing method (TOPPRA~\cite{toppra} or ours). We compare the joint change with the better single change.

\begin{results}{baxter}{\textbf{Planning under load on Baxter.} Each combination handled 576 requests.}
\begin{tabularx}{\linewidth}{Llrrrr}
\toprule
\rowcolor{shade}
\thd{Search} & \thd{Timing} & \thtwo{Planning}{passes \higher} & \thd{Timeouts \loweris} & \thtwo{Full pipeline}{passes \higher} & \thtwo{Mean planning}{time (ms) \loweris} \\
\midrule
VAMP & TOPPRA & 432 & 131 & 261 & 121.10 \\
\groupbreak
VAMP & Direct & 542 & 19 & 300 & 73.90 \\
Ours & TOPPRA & 550 & 15 & 306 & 84.21 \\
\groupbreak
Ours & Direct & \best{563} & \best{0} & \best{411} & \best{42.67} \\
\bottomrule
\end{tabularx}
\tnote{Both counts require independent verification. The 200~ms deadline applies to planning alone in the first count and to planning, verification, and replay together in the second.}
\end{results}

On Baxter, our joint revision passed \textbf{13 more requests} than the better single change, or \textbf{105 more} with verification and replay included. On the dual-Panda system, all combinations passed every planning request. With verification, the advantage fell to six requests.

\newpart{Replacing learned modules}
\section{Replacing complex modules with simple rules}

\subsection{Online association with a fixed detector}

SORT~\cite{sort} and ByteTrack~\cite{byte} show how explicit matching rules can link detections across frames. With YOLOX-X~\cite{yolox} fixed, we replace the TDLP-bbox~\cite{tdlp} association network with \textbf{GapReturn}. Both methods receive the same boxes and confidence scores. Neither has access to appearance features or future frames. For \tabref{gap}, we use TDLP-bbox weights trained on SportsMOT~\cite{sport}. We use TrackEval~\cite{trackeval} to compute HOTA and its association component AssA~\cite{hota}, as well as IDF1~\cite{idf}.

GapReturn uses linear assignment~\cite{assignment} to match detections to tracks one to one. When a target briefly disappears, a line segment represents its possible locations. When it reappears, the relative motion of nearby targets helps check its identity.

\begin{results}{gap}{\textbf{Online association on the SportsMOT validation set.} Results cover 45 videos.}
\begin{tabularx}{\linewidth}{Lrrr}
\toprule
\rowcolor{shade}
\thd{Metric} & \thd{TDLP-bbox} & \thd{GapReturn} & \thd{Change} \\
\midrule
Overall tracking (HOTA) \higher & 77.859 & \best{77.992} & +0.133 pts \\
Association accuracy (AssA) \higher & \best{69.255} & 68.942 & $-$0.314 pts \\
Identity F1 (IDF1) \higher & \best{83.014} & 79.780 & $-$3.234 pts \\
\groupbreak
Learned association parameters \loweris & 20,771,842 & \best{0} & $-$100\% \\
Lines of code \loweris & 2,212 & \best{119} & $-$94.6\% \\
Source size (bytes) \loweris & 135,859 & \best{3,524} & $-$97.4\% \\
\groupbreak
Association time (ms/frame) \loweris & 22.595 & \best{0.152} & $-$99.3\% \\
\bottomrule
\end{tabularx}
\tnote{Costs cover association only. TDLP-bbox ran on one A10 GPU and GapReturn on one CPU thread.}
\end{results}

GapReturn replaced a \textbf{20.77-million-parameter} association network with \textbf{119 lines of code}. On the hardware in \tabref{gap}, association time fell from 22.595 to 0.152~ms per frame. The two methods achieved similar HOTA scores, but GapReturn lost 3.234 points on IDF1, a measure of identity preservation.

\subsection{What appearance and future frames contribute}

Centerline adds OSNet~\cite{osnet} appearance similarity to the motion score. Offline methods can also track backward and use both passes to check identities and fill gaps. We compare against SparseTrack~\cite{sparse} for offline box-only tracking and against the matching online and postprocessed ARC-SORT~\cite{arc} configurations when appearance is available.

\begin{results}{tracking}{\textbf{Tracking with matched inputs and access to future frames.} Higher HOTA is better.}
\setlength{\tabcolsep}{3.9pt}
\begin{tabularx}{\linewidth}{Lllrrrr}
\toprule
\rowcolor{shade}
\multicolumn{3}{l}{\thd{Comparison}} & \multicolumn{2}{c}{\thd{DanceTrack (9)}} & \multicolumn{2}{c}{\thd{SportsMOT (30)}} \\
\rowcolor{shade}
\thd{Setting} & \thd{Our method} & \thd{Baseline} & \thd{Ours} & \thd{Base} & \thd{Ours} & \thd{Base} \\
\midrule
Boxes, online & GapReturn & TDLP-bbox & 67.987 & \best{71.857} & \best{81.178} & 77.128 \\
Boxes, offline & Two-way gap filling & SparseTrack & 67.142 & \best{67.233} & \best{81.121} & 68.140 \\
\groupbreak
Appearance, online & Centerline & ARC-SORT & \best{70.033} & 67.069 & \best{84.370} & 83.845 \\
Appearance, offline & Two-way appearance & ARC-SORT & \best{72.178} & 67.371 & \best{92.887} & 91.029 \\
\bottomrule
\end{tabularx}
\tnote{The original held-out splits contain 9 DanceTrack~\cite{dance} and 30 SportsMOT videos. All had been evaluated previously.}
\end{results}

Our appearance-based trackers beat the matched online and offline ARC-SORT baselines on both datasets. The box-only results varied by dataset. The SportsMOT box-only comparison in \tabref{tracking} uses the DanceTrack configuration, whereas \tabref{gap} uses an in-domain baseline.

\newpart{Camera motion estimation}
\begingroup
\setlength{\parskip}{6pt}
\subsection{Camera motion estimation from multiview geometry}

Given a monocular video and camera intrinsics, our solver matches RootSIFT features~\cite{sift,root} between keyframes and reconstructs local maps in overlapping windows. If both maps use the static background as their frame of reference, the relative rotation between them should remain constant throughout the overlap.

The solver uses this consistency check to identify windows affected by moving foreground objects. It relocalizes the camera using a neighboring map, refines poses by bundle adjustment~\cite{ba}, and recovers intermediate frames with bidirectional sparse optical flow~\cite{lk}.

Our solver, GLOMAP~\cite{glomap}, DROID-W~\cite{droid}, and WildPose~\cite{wildpose} recovered every frame of the 17 indoor videos. We use five sequences from the Bonn RGB-D Dynamic Dataset~\cite{bonn}, two from TUM RGB-D~\cite{tum}, and ten from Wild-SLAM MoCap~\cite{wildgs}. One sequence informed our diagnosis during development, so we report a re-evaluation.

We compute absolute trajectory error (ATE)~\cite{tum} as the root mean square distance between estimated and ground-truth camera centers after a single similarity alignment per sequence~\cite{umeyama}. Each sequence carries equal weight in the mean.

\begin{results}{ate}{\textbf{Absolute trajectory error on 17 indoor videos.} Values are in millimeters. Lower is better.}
\setlength{\tabcolsep}{7.3pt}
\begin{tabularx}{\linewidth}{Lrrrrrr}
\toprule
\rowcolor{shade}
\thd{Method} & \thd{Bonn (4)} & \thd{Bonn extra} & \thd{TUM (2)} & \thd{MoCap (10)} & \thd{Mean} & \thd{Median} \\
\midrule
GLOMAP & 78.28 & 58.35 & 25.78 & 413.33 & 268.02 & 58.76 \\
DROID-W & 23.84 & 18.49 & 10.27 & 5.49 & 11.13 & 7.14 \\
WildPose & 24.04 & 21.32 & 11.33 & 3.95 & 10.56 & 4.94 \\
\groupbreak
Ours & \best{14.37} & \best{9.76} & \best{6.25} & \best{3.84} & \best{6.95} & \best{4.83} \\
\bottomrule
\end{tabularx}
\tnote{The extra Bonn sequence is \emph{crowd3}. WildPose applies an additional border crop on Bonn, following its official configuration.}
\end{results}

Our geometric solver reduced mean ATE by \textbf{34.25\%} relative to WildPose. Most of the gain came from Bonn and TUM. On MoCap, each method had lower error on five of the ten videos.

\begin{results}{camera}{\textbf{Camera motion estimation costs.} Times are means per video, in seconds.}
\setlength{\tabcolsep}{5.9pt}
\begin{tabularx}{\linewidth}{Llrrrrr}
\toprule
\rowcolor{shade}
\thd{Method} & \thd{Device} & \thtwo{Core}{lines} & \thtwo{Source}{bytes} & \thtwo{Learned}{parameters} & \thtwo{Inference}{only \loweris} & \thtwo{Including}{startup \loweris} \\
\midrule
GLOMAP & 2 CPU cores & 13,121 & 723,191 & 0 & 855.11 & 881.80 \\
Ours & 2 CPU cores & \best{758} & \best{22,760} & 0 & \best{72.17} & \best{113.77} \\
\groupbreak
DROID-W & A10 & 5,257 & 273,168 & 0.438B & 185.26 & 455.43 \\
WildPose & A10 & 3,763 & 177,959 & 1.045B & 463.65 & 669.40 \\
\bottomrule
\end{tabularx}
\tnote{Each neural method used one A10 GPU and four CPU cores. Inference includes reading images, loading weights, and solving for poses. B denotes billions.}
\end{results}

On the hardware in \tabref{camera}, the \textbf{758-line} geometric solver ran on two CPU cores at \textbf{6.42$\times$} the inference speed of WildPose. Including startup for each video, the speedup was \textbf{5.88$\times$}.\par
\endgroup

\newpart{Adaptation and generalization}
\section{Rapid adaptation and generalization}

For each new robot, we allowed the LLM at most five rounds of program revision. Porting the interface counted as the first round.

\subsection{Transferring retargeting rules from G1 to H2}

To move from G1 with SONIC to H2 with TRACE~\cite{traceh}, the LLM adjusted the joint mapping, standing pose, foot geometry, and controller interface. It retained the rules for distributing trunk lean, solving inverse kinematics, and avoiding self-collisions.

We used a separate development motion to adapt the interface. We then froze the program and replayed 197 clips from the G1 evaluation on H2.

\begin{results}{h2}{\textbf{Transfer to H2 with TRACE.} Errors are in millimeters over 197 clips.}
\begin{tabularx}{\linewidth}{Lrrrrr}
\toprule
\rowcolor{shade}
\thd{Method} & \thd{Completed \higher} & \thd{Retargeting \loweris} & \thd{Tracking \loweris} & \thd{Imitation \loweris} & \thd{Penetration \loweris} \\
\midrule
EMR & \best{150/197} & 94.25 & 79.67 & 131.58 & 0.472\% \\
Pivot Lite & 146/197 & \best{80.94} & \best{71.54} & \best{116.89} & \best{0.336\%} \\
\bottomrule
\end{tabularx}
\tnote{Of 202 clips, 197 had valid inputs. The H2 program has 120 lines and 4,317 bytes. Paired comparisons use the verified records from the original runs.}
\end{results}

After one revision, Pivot Lite had \textbf{10.2\%} lower mean tracking error than EMR but completed four fewer clips. On clips both methods completed, the gap narrowed to 1.51~mm. This experiment establishes that the rules transfer across robots. Generalization to new motions requires a separate test.

\subsection{Generalizing from two arms to one}

When transferring the planner from dual-arm Baxter to single-arm Panda, the LLM retained bidirectional search and path shortening. To reduce the time spent navigating around obstacles, the fifth revision used the fingertip Jacobian to steer samples only at the start of the search.

We froze the first and fifth revisions and compared them with VAMP on 128 held-out layouts, using a single CPU core.

\begin{results}{panda}{\textbf{Single-arm planning on Panda.} Both comparisons use the same 128 held-out layouts.}
\begin{tabularx}{\linewidth}{L lrrr}
\toprule
\rowcolor{shade}
\thd{Comparison} & \thd{Method} & \thd{Passed \higher} & \thd{Solve time (ms) \loweris} & \thd{Joint-space length \loweris} \\
\midrule
Adaptation & Round 1 (P1) & \best{127/128} & 1.077 & 6.035 \\
 & Round 5 (P5) & \best{127/128} & \best{0.607} & \best{5.824} \\
\groupbreak
Same machine & VAMP & 125/128 & 1.377 & 9.053 \\
 & Round 5 (P5) & \best{127/128} & \best{0.633} & \best{5.838} \\
\bottomrule
\end{tabularx}
\tnote{Mean solve time and path length use only layouts solved by both methods in each pair. The two intersections contain 126 and 124 layouts, respectively.}
\end{results}

Both revisions passed 127 layouts. Across the 126 they both passed, the fifth revision reduced mean solve time by \textbf{43.64\%} relative to the first. It was faster on only 45 of those layouts. A small number of slow requests accounted for most of the reduction in the mean.

\newpart{Discussion}
\section{Discussion and conclusions}

\subsection{Which rules transfer, and what can the observations tell us?}

All four programs encode relationships that hold across instances. Each computes an input-specific solution at run time. The retargeter keeps a rule for distributing forward lean among joints but solves for a new pose in every frame. The planner reuses its search and timing strategies for each new path. This separation helps explain how a short program can generate diverse solutions.

What a rule can do depends on the information available at each decision. Repeated observations let the camera solver check a local map against its neighbor. A person's recent motion may tell a tracker where they will reappear after occlusion but still leave two plausible identities. For decisions that require semantic information, retaining an existing perception model may be valuable.

\subsection{When to optimize jointly and when to replace a module}

When a local metric disagrees with the task objective, downstream feedback can change which upstream program we choose. Selecting solely for reference pose accuracy would have led us to discard revisions that made several movements easier to track. When both modules can change, the Baxter experiment shows why adding up the effects of the individual changes can be misleading. The gain from joint optimization depends on which constraints the system must satisfy.

The scope of evaluation also matters. A final refinement step in camera motion estimation reduced mean error on short clips. The improvement disappeared on complete videos, so we left this step out of the final solver.

With inputs fixed, the cases where a simple rule and a complex module disagree can tell us more than the difference in their average scores. GapReturn came close to the association network on HOTA but lost some ability to preserve identities. Whether this trade-off is acceptable depends on the application.

\subsection{Related work and limitations}

FunSearch~\cite{funsearch} and AlphaEvolve~\cite{alpha} use executable tests to select programs. Evolution of Heuristics~\cite{eoh} evolves heuristics expressed in language and code, while ReEvo~\cite{reevo} uses reflections on candidate performance to guide the search. Trace~\cite{trace} optimizes workflows from execution traces, and TextGrad~\cite{textgrad} propagates language feedback across components.

We extend Weng's revised exploration procedure~\cite{skill} to ask how downstream behavior should change an upstream rule and which decisions a simpler program can take over. \appref{skill} gives the agent Skill we distilled from the four studies. Isolating its contribution requires holding the agent, tools, and search budget fixed.

All robotics experiments ran in simulation. A single performer supplied 47 of the 52 new G1 motions. We used SOMA inputs, whereas the EMR paper used SMPL-X~\cite{smplx}. The camera evaluation includes a sequence used for diagnosis. We did not measure development effort uniformly across the four studies. The reported times measure the cost of running each solver in its stated configuration.

\subsection{Conclusion}

Across these tasks, the experience worth retaining often concerned the relationship between decisions. A retargeter can use what the controller manages to track to decide how to distribute joint rotations. Two overlapping clips should agree on the camera's motion, a constraint that helps a geometric solver detect when it has anchored a map to a moving object. Heuristic learning writes such relationships into the solver for reuse on new inputs. Joint optimization broadens the feedback available for revising a program. Incremental replacement reveals which decisions simple rules can already handle.

\newpart{Supplementary experiments}
\appendix
\begingroup
\fontsize{10.45}{12.6}\selectfont
\setlength{\parskip}{3.2pt}
\section{Supplementary experiments and evaluation methods}

\subsection{G1 ablations and error definitions}\label{app:ablation}

With SONIC fixed, we changed only the share of forward lean assigned to the pelvis, from 0 to 0.75. \tabref{pelvis} reports mean paired differences for HOLD~\cite{hold}, CMU~\cite{cmu}, and 100STYLE~\cite{style}.

\begin{results}{pelvis}{\textbf{Change in error when the pelvis shares the forward lean.} Values are in millimeters.}
\begin{tabularx}{\linewidth}{Lrrrrr}
\toprule
\rowcolor{shade}
\thd{Source} & \thd{Clips} & \thd{Retargeting} & \thd{Tracking} & \thd{Imitation} & \thd{Reversals} \\
\midrule
HOLD & 8 & +0.63 & $-$1.97 & $-$0.22 & 3 \\
CMU & 8 & +1.51 & $-$4.07 & $-$0.87 & 6 \\
100STYLE & 14 & $-$6.32 & $-$6.12 & $-$14.11 & 6 \\
\groupbreak
All & 30 & $-$2.38 & $-$4.47 & $-$6.88 & 15 \\
\bottomrule
\end{tabularx}
\tnote{A reversal means retargeting error rose as tracking and imitation errors both fell. Negative changes favor the revision.}
\end{results}

Most of the drop in retargeting error came from 100STYLE. On HOLD and CMU, reference poses were less accurate on average, yet tracking and imitation improved.

\lead{Figure~\ref{fig:g1}.} The poses come from CMU 06\_07 at 2.06~s with SONIC fixed. Errors cover the full clip.

\lead{Errors.} We measure 3D distances at both hips, knees, ankles, shoulders, elbows, and wrists. We align hip midpoints for comparisons with the human and remove root translation for tracking. We average within clips first, then give each clip equal weight.

\lead{Completion.} A clip fails if any frame has a height error above 0.25~m at the pelvis, a wrist, or an ankle, or a root rotation error above 1~rad.

\subsection{Independent collision checks on public planning tasks}

We reuse MotionBenchMaker tasks~\cite{mbm} and the pRRTC~\cite{prrtc} return criterion. An independent collision check uses a common step size. Panda uses P5. Baxter tries a direct path, then synchronized arm plans, then a 14-dimensional search if needed. We evaluate geometry alone, without timing under load.

\begin{results}{paths}{\textbf{Paths returned and independently verified on MotionBenchMaker.}}
\begin{tabularx}{\linewidth}{lLrrrr}
\toprule
\rowcolor{shade}
\thd{Robot} & \thd{Method} & \thd{Returned \higher} & \thd{Verified \higher} & \thd{Mean length} & \thd{Time (ms)} \\
\midrule
Panda & pRRTC & \best{699/699} & 671 & 6.579 & 0.707 \\
 & Ours & \best{699/699} & \best{698} & \best{4.767} & 0.897 \\
\groupbreak
Baxter & pRRTC & \best{1,469/1,470} & 1,390 & 12.057 & 31.357 \\
 & Ours & 1,468/1,470 & \best{1,468} & \best{7.028} & 7.038 \\
\bottomrule
\end{tabularx}
\tnote{Mean length covers each method’s verified paths. We average time over requests that returned a path, using A10 kernel time for pRRTC and single-core CPU solve time for our planner.}
\end{results}

The verified sets differ. Discrete checks may miss collisions between samples. On additional Baxter shelf scenes, our planner passed more requests than pRRTC but took longer on average.

\subsection{Confidence intervals for the main differences}\label{app:intervals}

Paired bootstrap resampling~\cite{boot} gives the following 95\% confidence intervals. For mean tracking error (Pivot Lite minus EMR), the intervals are $[-5.12,-2.47]$~mm on the new G1 clips and $[-15.50,-1.32]$~mm on H2. The SportsMOT HOTA difference (GapReturn minus TDLP-bbox) has an interval of $[-2.372,3.052]$ points.

On Baxter, the joint change improved the planning pass rate over the better single change by 2.26 percentage points $[0.00,4.69]$. Including verification and replay, the gain was 18.23 points $[10.94,24.31]$.

\par\endgroup
\newpart{Solver details}
\section{Algorithms for the four tasks}\label{app:solvers}

\subsection{Motion retargeting}

\lead{Pose allocation and inverse kinematics.} Pivot Lite estimates forward lean in the human pelvis frame from the vector joining the hip midpoint to the shoulder midpoint. It clips the angle and allocates 75\% of it to the pelvis. Let $p$ and $u$ be the child and parent joint positions relative to the hip midpoint. The target $p-\alpha u$ interpolates between matching a joint position and matching a bone vector. We use $\alpha=0.9$ for the legs and $\alpha=0.8$ for the arms. The solver iteratively updates joint angles by damped least squares and enforces joint limits.

\lead{Self-collision avoidance.} When two body segments interpenetrate, the solver computes a separating displacement along the contact normal and projects it into joint space. To preserve fast motion, it temporally smooths only this correction. It then checks contacts again.

\subsection{Motion planning under load}

\lead{Bidirectional search.} The planner first tests a direct connection from start to goal. If blocked, it runs a bidirectional search in the style of RRT-Connect~\cite{rrt}. One tree extends toward a sample and the other attempts to connect to the new node. For two arms, the planner first holds one arm fixed while planning for the other, then synchronizes the paths by normalized arc length. A collision during synchronization triggers an attempt to move the arms in sequence. If necessary, the planner searches the full joint space of both arms.

\lead{Direct time parameterization.} Under piecewise constant acceleration, the solver expresses velocity, acceleration, and torque limits as linear inequalities in squared speeds at adjacent points. A backward pass bounds entry speeds and a forward pass selects feasible speeds. A later turn or load constraint can thus limit speed on an earlier straight segment.

\subsection{Multi-object tracking}

\lead{Online tracking from boxes.} GapReturn describes a track by the centerline of its box, its upper and lower endpoints, and its velocity. It extrapolates while the target remains visible. After a gap, it projects the new observation onto the segment between the last observed and predicted positions. A score combining position, scale, and detection confidence drives a one-to-one linear assignment. If relative positions and velocities of nearby tracks indicate an identity switch when a target returns, GapReturn corrects the assignment from the current frame onward.

\lead{Appearance and offline processing.} Centerline adds appearance similarity to the score and updates its appearance memory with matched observations. The offline box-only method compares forward and backward tracks to fill gaps. The offline appearance method also uses consistency within a track to choose a direction and check identities.

\subsection{Monocular camera motion estimation}

\lead{Local reconstruction.} RootSIFT matches connect keyframes. RANSAC~\cite{ransac} estimates the essential matrix, and two-view triangulation initializes 3D points. EPnP~\cite{epnp} recovers the remaining keyframe poses. Levenberg--Marquardt iterations~\cite{levenberg,marquardt} minimize reprojection error.

\lead{Map correction and trajectory recovery.} The solver compares the relative rotations of two windows at the start and end of their overlap. A substantial change prompts a relocalization check using the neighboring map. After map alignment, robust bundle adjustment jointly refines camera poses, 3D points, and the exposure time offset between image rows. Bidirectional pyramidal Lucas--Kanade flow~\cite{lk} tracks projected 3D points to recover intermediate poses.

\newpart{Heuristic Learning Skill}
\section{The Heuristic Learning Skill}\label{app:skill}
We adapted Weng's revised exploration policy~\cite{skill} for the four tasks in this report. The last two rows in Section~\ref{sec:experiments} show how to test joint optimization and incremental module replacement.

\subsection{Instructions for the coding agent}

Revise a program using task feedback. Find decisions that repeatedly go wrong, propose alternatives, and design small experiments that tell you what to try next.

Keep two records. For each case, note what the program saw and why it chose as it did. After each round, note which results changed your mind and what you most want to test next.

\begingroup
\newcommand{\skillstep}[2]{\par\noindent\hangindent=18pt\hangafter=1\makebox[18pt][l]{\bfseries\color{accent}#1.}#2\par}
\skillstep{1}{Replay similar successes and failures side by side. Where did the program lose the information that distinguished them? Separate what you observed from what you think caused it.}
\skillstep{2}{For each proposed solution, find a case where it would choose differently from the current program. If you have spent two rounds tuning parameters, pick an assumption all the solutions share and try to disprove it.}
\skillstep{3}{To choose between rules, find inputs on which they disagree. To challenge the whole approach, find inputs on which the rules agree but a different explanation predicts the opposite. Before changing an input, ask whether the correct answer should change too.}
\skillstep{4}{Run the smallest experiment that could change your choice. First write down what you would do under each outcome. Save per-case predictions and identify the cases each version fixes, breaks, or still gets wrong.}
\skillstep{5}{After a new best result, try removing or merging old rules. Replay the failures those rules once fixed. Leave one suggestion for what to try first the next time you see a similar pattern.}
\endgroup

\subsection{What to try next}\label{sec:experiments}
\begingroup
\fontsize{10.25}{12.1}\selectfont
\setlength{\tabcolsep}{7pt}
\setlength{\aboverulesep}{0pt}\setlength{\belowrulesep}{0pt}
\arrayrulecolor{slate}
\noindent\begin{tabularx}{\linewidth}{@{}>{\raggedright\arraybackslash}p{.306\linewidth}L@{}}
\toprule
\addlinespace[4pt]
\textbf{What you observe} & \textbf{First experiment}\\
\addlinespace[4pt]
\midrule
\addlinespace[4pt]
Five implementations almost always choose the same answer. & Pick a case where two should disagree. Trace both execution paths to the point where they converge again.\\
\addlinespace[5.5pt]
Two rounds have gone into reranking candidates. & Count how often the correct answer is missing from the candidate set. Hold the ranker and budget fixed and change only candidate generation.\\
\addlinespace[5.5pt]
Adding a cue hurts performance, but removing it does too. & Use the cue only for generation, only for filtering, then only for scoring. Check where it helps and what it displaces.\\
\addlinespace[5.5pt]
Two changes help separately but behave erratically together. & Run the original, each change alone, and both together on identical inputs at the same numerical precision. Track which cases each version fixes.\\
\addlinespace[5.5pt]
The ranking reverses between a pilot test and deployment. & Change one condition at a time, starting with the most likely cause. Find the change that reverses the ranking.\\
\addlinespace[5.5pt]
Upstream accuracy improves, but the downstream system struggles. & Feed each upstream output to the same downstream program. Measure upstream accuracy, downstream error, and final task performance. If you can edit both programs, revise them and their interface together. Compare against changing either program alone.\\
\addlinespace[5.5pt]
No one can say what problem a long-standing complex module solves. & Keep the rest of the system fixed. Let a simple rule take over one decision. Replay cases where the two versions disagree. Keep what works and move on to the next decision.\\
\addlinespace[4pt]
\bottomrule
\end{tabularx}
\par\endgroup

\newpart{References}
\phantomsection\addcontentsline{toc}{section}{References}
\begingroup
\fontsize{10.15}{12.2}\selectfont
\setlength{\parskip}{0pt}
\let\standardbibliography\thebibliography
\renewcommand{\thebibliography}[1]{%
  \standardbibliography{#1}\setlength{\itemsep}{6.5pt}
  \setlength{\parsep}{0pt}\interlinepenalty=10000\relax\raggedright}

\endgroup
\end{document}